\documentclass[10pt,letterpaper]{article}
\usepackage[textwidth=5.65in,textheight=9in,centering]{geometry}
\usepackage{times,natbib,microtype,titlesec,xurl}
\setcitestyle{authoryear,round,citesep={;},aysep={,},yysep={;}}
\titleformat{\section}{\large\bfseries\raggedright}{\thesection}{0.8em}{}
\titleformat{\subsection}{\normalsize\bfseries\raggedright}{\thesubsection}{0.8em}{}
\titlespacing{\section}{0pt}{9pt plus 2pt minus 1pt}{4pt}
\titlespacing{\subsection}{0pt}{7pt plus 2pt minus 1pt}{2pt}
\titlespacing{\paragraph}{0pt}{5pt plus 2pt minus 1pt}{0.7em}

\usepackage{bm}
\usepackage{amsmath,amssymb,amsthm,mathtools}
\usepackage{booktabs,graphicx,tabularx,xcolor,hyperref,url}
\hypersetup{hidelinks,
  pdftitle={Repair Inference after Representation-Alignment Failure},
  pdfauthor={Qunjie Huang and Weina Zhu}}
\renewcommand{\eqref}[1]{\textup{(\ref{#1})}}
\title{\bfseries Repair Inference after\\Representation-Alignment Failure}
\author{Qunjie Huang \qquad Weina Zhu\thanks{Corresponding author.}\\[3pt]
  \normalsize Yunnan University, China\\
  \small\href{mailto:huangqunjie@stu.ynu.edu.cn}{\texttt{huangqunjie@stu.ynu.edu.cn}}
  \qquad\href{mailto:zhuweina@ynu.edu.cn}{\texttt{zhuweina@ynu.edu.cn}}}
\date{}
\begin{document}
\maketitle

\begin{abstract}
When an alignment map reduces retrieval accuracy, which component should
we replace, and can rescaling its output restore the original accuracy?
We compare radius and direction swaps between ridge and Procrustes maps
for electroencephalography (EEG) to image retrieval.
On THINGS-EEG2, direction explains more of the change in the accuracy gap
between maps across participants included in versus excluded from encoder
training. Replacing the radius helps both groups, so its gains largely
cancel in this contrast. For excluded participants, radius replacement
recovers 3.46 percentage points more than direction replacement in the
initial TSconv experiment and 3.04 points on average across three additional
training seeds. The ordering does not recur in a second cohort.
We then compute exact accuracy bounds using evaluation labels to choose
positive scales for fixed, centered outputs before restoring the mean.
For a second EEG encoder, a shared scale per map and panel falls 0.76 points
short of the centered reference, even at its optimum. A separate scale for
each query can exceed the reference by 7.96 points. On OfficeHome, even this
querywise optimum remains 9.43 points below the unmodified image--text
reference. The bounds distinguish cases where scale selection alone
cannot suffice from those where a label-free selection rule remains an
open question.
\end{abstract}

\section{Introduction}
\label{sec:introduction}

When a representation-alignment correction underperforms a task reference,
what should change next?
Failure alone leaves two questions: which component replacement recovers
more accuracy, and whether the repair family can reach the reference.
These questions arise in multimodal alignment and cross-subject transfer
\citep{sucholutsky2023alignment,hew2019euclidean,rodrigues2019rpa}.
A weaker replacement forgoes recoverable accuracy; tuning can improve
accuracy without reaching the reference.
What evidence establishes replacement gains and the repair family's limits?

Representational similarity measures compare neural or model
representations
\citep{kriegeskorte2008rsa,kornblith2019cka,williams2021shape}.
Several measures also quantify average agreement between optimal linear
predictors across a distribution of tasks \citep{harvey2024decodable}.
Empirically, the link to task behavior depends on evaluation data \citep{ciernik2025objective}.
In multimodal tasks, it also depends on the balance of shared and
modality-specific task information \citep{tjandrasuwita2025emergence}.
These relationships alone do not determine which component replacement
recovers more accuracy.

Functional alignment and repair studies already evaluate such task effects.
Model stitching tests whether connecting parts of different networks
preserves task performance \citep{bansal2021stitching,csiszarik2021matching},
including on ImageNet
\citep{deng2009imagenet,russakovsky2015imagenet,smith2025stitching}.
Retrieval repairs target hubness: a few candidates recur as nearest
neighbors.
Changing mapping objectives or direction can reduce hubness and improve
retrieval \citep{lazaridou2015hubness,shigeto2015ridge}.
\citet{huang2026sattc} improve cross-subject image retrieval from
electroencephalography (EEG) signals by calibrating similarities
with unlabeled test data.
\citet{sato2026hubness} test class-score corrections for bias from
reduced image--text separation.
Does the component assigned greater attribution for a measured accuracy
contrast also yield the larger gain when replaced?

Feature importance for explaining a prediction can differ from feature
importance for changing it \citep{mothilal2020dice,mothilal2021unifying}.
Recourse research evaluates which feasible actions achieve a desired
outcome \citep{ustun2019recourse,karimi2021recourse}.
We ask how much accuracy is lost when an explanation of a difference
between groups guides a repair intended for one group.
We exchange the radius (length) and direction of centered outputs from
ridge regression and orthogonal Procrustes maps.
The same exchange outputs support both attribution and repair comparisons.
Attribution decomposes the change in the ridge--Procrustes accuracy gap
between people included in and excluded from encoder training.
Repair compares replacement gains for excluded people.
A component that helps both groups equally drops out of the contrast.
We therefore also decompose the loss within the excluded group and compare
both explanations with direct replacement gains.

Even the stronger tested repair may fall short of the reference.
Can an untested member of the repair family recover it?
Failed stitching leaves open whether a suitable linear mapping was not
found or whether the representations are not linearly mappable
\citep{smith2025stitching}.
Unsupervised validation compares fitted candidates without target labels
\citep{you2019selection,saito2021validation}.
Recourse verification instead tests feasibility over complete sets of
allowable actions \citep{kothari2024recourse}.
We compute exact capacity---the highest attainable accuracy---over all
positive scales of centered map outputs.
We scale before adding back the mean, keeping maps, means and galleries
fixed.
Using evaluation labels, we compute the optimum with one scale per map
and, separately, one per query.
Each optimum determines whether the reference is attainable under that
scale constraint.
If even the querywise optimum falls short, no positive-scale choice on
these fixed paths can recover the reference.

\begin{figure}[!t]
\centering
\includegraphics[width=\linewidth]{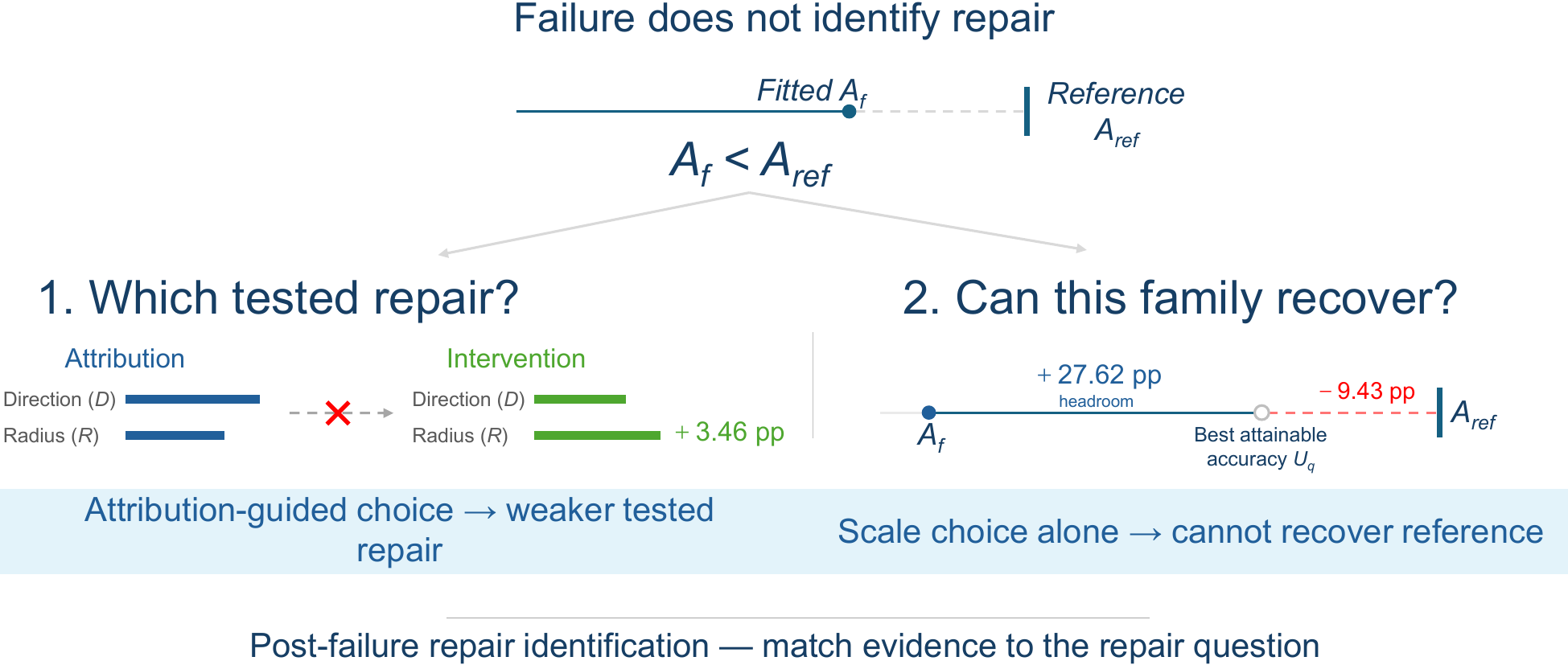}
\caption{\textbf{Failure does not identify repair.}
$A_f$ and $A_{\mathrm{ref}}$ denote fitted-correction and reference
accuracies.
Bars and line segments are schematic; results average over people (left)
and target domains (right).
\textbf{Left (THINGS-EEG2 \citep{gifford2022things}, TSconv seed 42).}
D and R denote the direction and radius (length) of centered map outputs.
Blue bars (attribution) show component contributions to the change in the
ridge--Procrustes accuracy gap between people included in and excluded
from encoder training.
Green bars (intervention) show accuracy gains over ridge for excluded
people after replacing its radius or direction with Procrustes'.
The red cross marks the opposite rankings.
Following attribution would select direction, forgoing $3.46$ percentage
points (pp) of mean recovery relative to radius replacement.
\textbf{Right (OfficeHome \citep{venkateswara2017officehome}):}
the family scales centered outputs before adding back the mean, keeping
maps, means and retrieval candidates fixed.
Using evaluation labels, we compute the exact highest attainable accuracy
$U_q$ with a separate positive scale for each query.
The available improvement (headroom) is $U_q-A_f=27.62$ pp, yet
$U_q-A_{\mathrm{ref}}=-9.43$ pp against the unmodified reference.
No positive-scale choice in this family can recover the reference.}
\label{fig:object}
\end{figure}

On THINGS-EEG2 \citep{gifford2022things}, the choice of contrast changes
which component receives more credit.
At the cohort mean, direction dominates attribution of the change in the
ridge--Procrustes accuracy gap between people included in and excluded from
encoder training.
This holds under both allocation orders and all mixtures using the same
weights in both roles.
Yet for excluded people, replacing ridge's radius with Procrustes' recovers
4.43 percentage points, versus 0.97 for replacing direction.
Following attribution would choose the weaker tested repair, forgoing
3.46 points of mean recovery.
All ten people show this advantage in the initial TSconv experiment.
Three further training seeds reproduce the mean ordering, with individual
exceptions. Attributing the loss within the excluded group also favors
radius at the mean.
One scalar per source fit, estimated from fitting data, retains 4.32 points
of recovery without evaluation labels.
In the Cogitate cohort recorded at the University of Birmingham
\citep{liu2026cogitate}, the matched analysis does not reproduce the
radius-over-direction ordering (Section~\ref{sec:external}).

Our second finding is that large gains within a repair family can still
leave the reference unattainable.
Using evaluation labels, we compute the exact maximum accuracy over the
fixed positive-scale paths with one scale per query, $U_q$.
In OfficeHome image--text retrieval \citep{venkateswara2017officehome},
on four fixed rank-44 maps,
this optimum improves on the fitted correction by 27.62 percentage points
yet remains 9.43 points below the unmodified reference.
Task validation already favors the reference; exact capacity additionally
excludes reference recovery by any positive-scale choice on these fixed
paths.
For the same excluded THINGS participants, the preselected Shared Temporal
Attention Encoder (STAE) \citep{wu2026ats} instead has $U_q$ 7.96 points
above its subject-centered reference.
Even the best shared scale per map and panel falls 0.76 points short of
that reference on average. Choosing a separate scale with access to each
answer gives an upper bound on what a predictor could achieve on those
queries (Section~\ref{sec:capacity}).

\section{Repair Identification: Measurements and Study Design}
\label{sec:repair-identification}

\paragraph{Measurements and repair questions.}
Both studies measure top-1 accuracy: how often the highest-ranked candidate
is correct. A query is an item to match; its candidate set is the gallery.
An evaluation panel fixes queries, candidates and correct matches.
Attribution allocates an accuracy contrast across components; replacement
gain measures the effect of exchanging one component. We test whether greater
attribution selects the stronger replacement (Section~\ref{sec:external}).
Capacity asks whether any positive output scale can reach an external reference:
$U_c$ allows one scale per fitted map and panel, and $U_q$ one per query.
Both optima use evaluation labels (Section~\ref{sec:capacity}).

\paragraph{Comparison conditions and references.}
Each within-role comparison fixes queries, gallery, scores, tie rules and
averaging weights. Component exchanges reuse ridge and Procrustes ($T_1$)
outputs and their shared visual mean, replacing only centered output length
(radius) or direction. Attribution concerns the included--excluded role
contrast; repair gains use excluded-role ridge as baseline. For the
convolutional EEG encoder TSconv, excluded ridge is below $T_1$ but above
domain centroid removal (DCR), which subtracts each person's mean representation.
Capacity fixes the map and means, varying only positive scale before mean
add-back and unit normalization. Its external reference $T_0$ is DCR for EEG
and the unmodified representation for OfficeHome.

\begin{table}[t]
\caption{\textbf{Information and timing contracts.}
Source denotes fitting/validation; target denotes transfer evaluation.
An arm is one correction; gallery size counts candidates per query.
Geometry selection scores representation agreement; task selection scores
retrieval. UoB and PKU are Cogitate sites. Exchanges use fixed outputs without
query correctness; evaluation labels score all arms and additionally optimize
capacity. Appendices~\ref{app:protocol}--\ref{app:matched-membership} give full rules.}
\label{tab:evidence-contracts}

\centering
\small
\setlength{\tabcolsep}{3.8pt}
\renewcommand{\arraystretch}{1.10}

\begin{tabularx}{\linewidth}{
    @{}
    >{\raggedright\arraybackslash}p{0.17\linewidth}
    >{\raggedright\arraybackslash}p{0.30\linewidth}
    >{\raggedright\arraybackslash}X
    >{\raggedright\arraybackslash}p{0.17\linewidth}
    @{}
}
\toprule
\textbf{Study}
&
\textbf{Fit / evaluation contract}
&
\textbf{Allowed evidence / timing}
&
\textbf{Reporting unit}
\\
\midrule

\textbf{THINGS components}
&
8-person map fit; matched included/excluded evaluation;
200-way galleries.
&
TSconv discovery, then three additional training seeds.
Source-scalar recipe frozen before STAE rule outcomes.
&
10 people;
45 contexts per person per role.
\\[2pt]

\textbf{Matched UoB}
&
44-person map fit; identity-disjoint fit/evaluation halves;
10-way galleries.
&
Same four arms; component/capacity forecasts frozen before target endpoint.
&
46 people.
\\[2pt]

\textbf{STAE capacity}
&
Original ridge maps and 200-way galleries fixed.
&
Source scalars fixed; all positive scales allowed.
Exposed-cohort capacity analysis.
&
10 people;
450 contexts in total per role.
\\[2pt]

\textbf{OfficeHome capacity}
&
One OpenCLIP encoder; fixed maps and 10-way galleries.
&
45/10/10 geometry/source-task/target classes.
Full positive-scale envelope frozen before outcomes.
&
4 overlapping domain routes.
\\[2pt]

\textbf{PKU forecast}
&
Same UoB model/map bank; 10-way galleries.
&
Forecast frozen before PKU access;
preliminary evaluation (Appendix~\ref{app:pku-interim}).
&
15 interim people;
46 shared models/person.
\\

\bottomrule
\end{tabularx}
\end{table}

\paragraph{Matched roles and allowed information.}
THINGS uses 200-way galleries drawn from the 1,654 encoder-training concepts
(object categories) of THINGS-EEG2 \citep{gifford2022things}, separately from
its 200 test concepts. Ten fixed leave-one-subject-out (LOSO) encoders each
exclude one person. A matched context pairs an included and excluded evaluator
under the same encoder, maps and gallery. Both evaluators and the evaluation concepts are held out from the
eight-person map fit and ridge selection. Each evaluator's unlabeled responses
to fitting concepts supply its DCR centroid.
Nine evaluator pairings crossed with five concept folds give 45 contexts per
person per role. A person's two roles use different saved encoders across
contexts; this comparison does not isolate a causal effect of membership.

\paragraph{Rule timing and prior exposure.}
Table~\ref{tab:evidence-contracts} distinguishes when rules were fixed relative
to outcomes. TSconv discovery motivated the source-scalar recipe; it was frozen
before STAE rule outcomes on the same people. Matched Cogitate UoB (University
of Birmingham) tests a frozen component prediction under a different task.
Its later capacity forecast precedes a new endpoint on the previously analyzed
cohort. OfficeHome \citep{venkateswara2017officehome} also reuses analyzed routes;
the full positive-scale range was fixed before new capacity outcomes.
PKU forecasts precede data access; the 15-person evaluation is preliminary
(Appendix~\ref{app:pku-interim}). Supporting score analyses use 654 concepts
with prior geometry exposure but withheld task outcomes.

\paragraph{Empirical scope and aggregation.}
Except for the explicit TSconv training-seed comparison, EEG experiments
use a single training seed (42). We interpret these as diagnostics of
fixed models and panels, with no estimate of stability under retraining.
Neural summaries average within physical person, then weight people equally. Contexts, folds, path points, queries
and architectures do not increase population sample size.
OfficeHome weights classes and domains equally across four routes, each holding
out one domain and fitting on the other three; shared sources induce dependence.
Bootstrap intervals resample fixed person summaries without refitting. They
are descriptive resampling ranges, not calibrated population confidence
intervals. Person counts describe cohort recurrence. Appendix~\ref{app:protocol}
gives full protocols, including the distinct sealed-target test.

\section{Explaining a gap between groups and repairing one group}
\label{sec:external}
\label{sec:repair-transfer}

\begin{figure}[t]
\centering
\includegraphics[width=\linewidth]{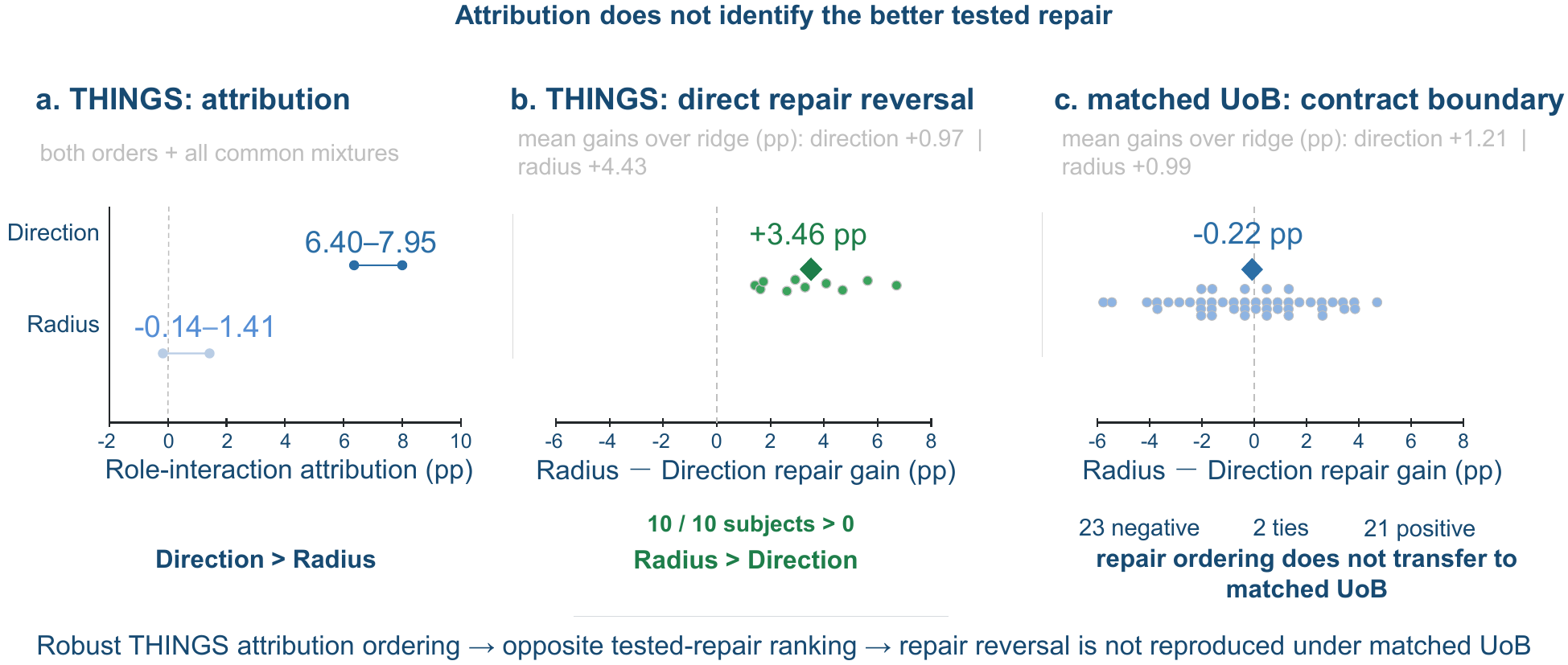}
\caption{\textbf{Component rankings depend on the contrast.}
\textbf{(a)} THINGS TSconv attribution (seed 42) decomposes the change in the
ridge--Procrustes accuracy gap between encoder-included and excluded people.
At the cohort mean, direction receives $6.40$--$7.95$ percentage points and
radius $-0.14$--$1.41$. Segments span both allocation orders and every
mixture with the same weights in both roles; they are not uncertainty intervals.
\textbf{(b,c)} $G_R$ and $G_D$ are excluded-role accuracy gains over ridge
from replacing its radius or direction with the Procrustes component.
Their difference, $\Delta_{\mathrm{repair}}=G_R-G_D$, averages $+3.46$
points in THINGS and is positive in all ten people. In matched UoB it
averages $-0.22$ points: 21 positive, 23 negative and two tied people.
Dots are people; diamonds are means. Cohorts retain their respective
protocols and are not pooled.}
\label{fig:component-repair}
\end{figure}

\subsection{Matched radius and direction replacements in THINGS}

Does the component explaining the larger included--excluded performance
difference also offer the stronger repair for excluded people? The same four
matched arms test this inference. For the initial TSconv fit in THINGS,
attribution of the role contrast favors direction, yet
radius replacement gains 4.43 points over excluded ridge, versus 0.97 for
direction, and wins in all ten people. Recovery also persists with one scale
per fitted map estimated from fitting data. This rule gains 4.32 percentage points over ridge for TSconv excluded
people, compared with 4.43 for query-specific radius replacement
(Section~\ref{sec:source-scalar}; Table~\ref{tab:source-fixed-scalar}).

For a given query, write the nonzero centered Procrustes and ridge outputs
as $h_T=r_Tu_T$ and $h_R=r_Ru_R$. Their Euclidean lengths are
$r_T=\|h_T\|$ and $r_R=\|h_R\|$, and their unit directions are
$u_T=h_T/r_T$ and $u_R=h_R/r_R$. Within each evaluation role, let $t,r,a,b$
denote the top-1 accuracies of the four arms below. The second row gives
their query vectors before normalization:
\[
\begin{array}{c|cccc}
\text{accuracy} & t & r & a & b\\
\text{query vector}
 & \mu+r_Tu_T & \mu+r_Ru_R & \mu+r_Tu_R & \mu+r_Ru_T
\end{array}
\]
Here $\mu$ is the shared fitted visual mean. Query vectors are normalized
to unit length and scored by dot product with unit candidates (cosine similarity).
Arm $a$ replaces radius and $b$ direction, without refitting maps or
regularization. Excluded gains are $G_R=a-r$ and $G_D=b-r$.
On the same four arms, choosing direction
instead of radius costs $G_R-G_D=a-b$, averaging 3.46 percentage points.
This is a paired, retrospective comparison of the two tested choices.

Arm $a$ reaches 29.16\% versus $T_1$'s 29.07\%, establishing neither
superiority nor statistical equivalence. The reverse exchange $b$ reduces
$T_1$ accuracy by 3.37 points on average, with decreases in all ten people.
Removing the shared mean
eliminates the ridge--Procrustes ranking reversal between roles but lowers
absolute accuracy (Appendix~\ref{app:matched-membership}).

\subsection{How a shared gain cancels in the role contrast}

The attributed contrast is $J=(r-t)_{\rm included}-(r-t)_{\rm excluded}$.
Starting from $T_1$, direction-first replacement follows $t\to a\to r$;
radius-first follows $t\to b\to r$. Let $w\in[0,1]$ weight the first order,
using the same weight in both roles. Each order, and every such mixture,
allocates the within-role gap $r-t$ to direction and radius. Their
included-minus-excluded differences are $J_D(w)$ and $J_R(w)$, with
$J_D(w)+J_R(w)=J$. Direction dominance means $J_D(w)>|J_R(w)|$.
All contributions are affine in $w$, so the two endpoint checks suffice
(Appendix~\ref{app:matched-membership}, including the excluded-loss test).
The repair difference $a-b$ is independent of this allocation.

Direction dominates the TSconv role contrast for every common weight in
all ten people (Figure~\ref{fig:component-repair}). At the mean, radius
instead dominates the excluded loss: its contribution is $-4.43$ to $-3.37$
points, versus direction's $-0.97$ to $+0.08$. Both dominance
properties hold jointly for every common weight in $8/10$ people.
The direct repair advantage $a-b$ is positive in $10/10$.

At the cohort mean, attribution of the excluded-role loss agrees with the
repair ordering: both favor radius. The mismatch appears when attribution
of the role contrast is used to rank repairs within the excluded role.
Radius replacement improves included accuracy by 4.57 points and excluded
accuracy by 4.43 points. Under the direction-first allocation, these gains
enter the role contrast with opposite signs, leaving a radius contribution
of only $-0.14$ points. A repair gain present in both roles can therefore
be weak in their contrast while remaining useful within each role.

\paragraph{Training variation in THINGS.}
Following the seed-42 analysis, we repeated the TSconv component comparison
with three prespecified training seeds (0, 1 and 2). Each run retrained all
ten leave-one-subject-out models for 150 epochs, retaining only the final
checkpoint. We kept the same participants and concept folds, reselected the
ridge penalty and refitted the maps in each context.
For every seed, direction dominated the mean role contrast under both
allocation orders, while replacing radius yielded the larger mean gain
in the excluded group (Table~\ref{tab:seeds}). The mean paired advantage
across the three added seeds was 3.038 percentage points (sample standard
deviation 0.275). No added seed reproduced the original unanimity across
individuals.

\begin{table}[tb]
\centering
\caption{\textbf{TSconv component comparisons on THINGS-EEG2.}
$G_R$ and $G_D$ are excluded-role gains over ridge in percentage points.
$J_D$ and $J_R$ give the ranges of the mean interaction contributions over
both attribution orders. The last column counts people with $G_R>G_D$.
We averaged 45 contexts within each role per person, then averaged the
ten paired summaries. Ranges reflect allocation choices.}
\label{tab:seeds}
\small
\setlength{\tabcolsep}{4pt}
\begin{tabular}{@{}lrrrrrc@{}}
\toprule
Seed & $G_R$ & $G_D$ & $G_R-G_D$ & $J_D$ & $J_R$ & People\\
\midrule
42 (initial) & 4.43 & 0.97 & 3.46 & $[6.40,7.95]$ & $[-0.14,1.41]$ & 10/10\\
\midrule
0 & 4.55 & 1.45 & 3.10 & $[7.30,8.17]$ & $[-0.07,0.80]$ & 9/10\\
1 & 4.60 & 1.33 & 3.28 & $[6.86,7.93]$ & $[0.19,1.27]$ & 9/10\\
2 & 4.00 & 1.27 & 2.74 & $[6.45,8.04]$ & $[-0.54,1.05]$ & 8/10\\
\bottomrule
\end{tabular}

\smallskip
\raggedright\footnotesize Differences use unrounded means. The three added
runs vary initialization, dropout and sample order. Some epoch permutations
coincide across runs. These runs reuse the same ten participants.
\end{table}

\subsection{The matched UoB prediction fails}

A frozen UoB prediction requires direction-dominant interaction and
radius-dominant excluded loss. It fails at the mean and holds in $0/46$
people. Radius improves excluded ridge by 0.99 points, versus 1.21 for
direction. The radius-minus-direction difference averages $-0.22$ points, with 21
positive, 23 negative and two tied people.
Both replacements improve mean accuracy; the failed prediction concerns
their ordering and attribution pattern. DCR and $T_1$ exceed 10\% chance in
all 46 excluded people. UoB's partial-polar map retains only directions
supported by fitting data; gallery size and fitting support also differ.
These conditions limit transfer without identifying a population cause.
Appendix~\ref{app:matched-membership} retains the separate 12-person scalar
and radius-exchange failures.

\subsection{Recovery with one scale fitted on source data}
\label{sec:source-scalar}

This control uses one positive scale per map. Define
$\operatorname{norm}(v)=v/\|v\|$ for nonzero $v$.
$\mathbb E_{\rm fit}$ averages fitting person--concept pairs equally over
eight people and their concepts. The scale $s$ is their geometric mean
Procrustes-to-ridge length ratio; the repaired query is $\hat z$:

\begin{equation}
 s=\exp\!\left\{\mathbb E_{\rm fit}\!\left[
 \log\frac{\|h_T\|}{\|h_R\|}\right]\right\},\qquad
 \hat z=\operatorname{norm}(\mu+s h_R).
 \label{eq:source-repair}
\end{equation}
Both lengths must be positive and $\mu+s h_R\ne0$. Ridge regularization
uses validation within fitting people and concepts. The same $s$ serves all
queries in both roles. Scaling precedes mean add-back: for a nonzero output,
$\operatorname{norm}(\mu+s h_R)=\operatorname{norm}(h_R+\mu/s)$.
It changes the output-to-mean ratio and hence can change cosine rankings.
Table~\ref{tab:source-fixed-scalar} retains ridge, DCR and $T_1$ comparisons;
TSconv excluded recovery remains just below $T_1$.

The recipe was frozen before testing STAE on the same ten people. Gains
are positive in every person in both roles: 4.28 excluded and 10.58 included
points over ridge. Excluded accuracy remains below DCR and $T_1$.
Section~\ref{sec:capacity} tests whether any scale can close that deficit.

\begin{table}[t]
\caption{\textbf{Source-fitted recovery can leave a reference deficit.}
Top-1 accuracy (\%), averaged equally across ten people per role.
$\Delta$ is scaled ridge minus ridge in percentage points; differences use
unrounded means. DCR is centering and T1 is Procrustes.}
\label{tab:source-fixed-scalar}

\centering
\small
\setlength{\tabcolsep}{5.2pt}
\renewcommand{\arraystretch}{1.08}

\begin{tabular*}{\linewidth}{
    @{\extracolsep{\fill}}
    ll
    rrrrr
    @{}
}
\toprule
\textbf{Encoder}
&
\textbf{Role}
&
\textbf{DCR}
&
\textbf{T1}
&
\textbf{Ridge}
&
\textbf{Scaled ridge}
&
\textbf{$\Delta$ vs.\ ridge}
\\
\midrule

TSconv
&
Included
&
46.05
&
57.08
&
60.54
&
65.15
&
+4.61
\\

&
\textbf{Excluded}
&
22.40
&
29.07
&
24.73
&
\textbf{29.04}
&
\textbf{+4.32}
\\[2pt]

STAE
&
Included
&
66.53
&
67.29
&
61.46
&
72.04
&
+10.58
\\

&
\textbf{Excluded}
&
22.32
&
23.56
&
13.77
&
\textbf{18.05}
&
\textbf{+4.28}
\\

\bottomrule
\end{tabular*}
\end{table}

\section{Headroom Can Misstate Family Sufficiency}
\label{sec:capacity}

The STAE deficit in Table~\ref{tab:source-fixed-scalar} leaves open whether
another scale can recover the reference. We separate the improvement
available from a better common scale from the additional improvement
available when each query may use its own scale. We then compare these exact
capacities with the external reference. This yields different conclusions
on the fixed STAE and OfficeHome paths: querywise reference recovery is
attainable in STAE and excluded in OfficeHome.

\subsection{Exact capacity of the declared scale family}

Fix a map, its mean $\mu$, $n$ queries and $K$ unit candidate vectors
$y_1,\ldots,y_K$. Query $i$ has centered output $h_i$ and correct candidate
index $c_i$. Its path is $q_i(\alpha)=\mu+\alpha h_i$ for $\alpha>0$.
Cosine scoring is defined on
$\mathcal A_i=\{\alpha>0:q_i(\alpha)\ne0\}$;
$\mathcal A=\bigcap_i\mathcal A_i$ contains scales legal for all queries.
The fitted rule has nonzero outputs, so $\mathcal A$ is nonempty.
On a legal scale, query normalization cancels from candidate comparisons:
\[
 m_{ij}(\alpha)=\alpha h_i^\top(y_{c_i}-y_j)
             +\mu^\top(y_{c_i}-y_j),\qquad j\ne c_i.
\]
Here $\top$ denotes transpose and $m_{ij}$ is the correct candidate's
score advantage over competitor $j$ before normalization. These affine
margins (linear plus constant) and the original tie rule define a winning
interval. Its intersection with $\mathcal A_i$ is the legal winning set
$I_i$, possibly empty or split by a zero-output scale. Valid isolated wins
are retained. For fixed weights $w_i\ge0$ summing to one, let
$\mathbf1\{\cdot\}$ indicate a true condition. Then

\begin{equation}
 U_c=\max_{\alpha\in\mathcal A}\sum_{i=1}^n w_i\mathbf1\{\alpha\in I_i\},
 \qquad U_q=\sum_{i=1}^n w_i\mathbf1\{I_i\ne\varnothing\}.
 \label{eq:capacity}
\end{equation}
$U_c$ is the best common-scale accuracy; $U_q$ permits a separate legal
scale per query ($I_i\ne\varnothing$ means a winning scale exists).
Both use evaluation labels. Optimization is separate for each map, panel
and role, before fixed-weight aggregation; OfficeHome shares one common
scale across the role's full route panel. Formula accuracies are fractions;
reported differences are percentage points.

The finite endpoints of the winning intervals and all zero-output scales
partition the positive axis. Each query's win indicator is constant on every
open segment between consecutive events, including the unbounded tail.
Checking these segments and each legal endpoint suffices, even when a tie
allows a win at only one scale.
Appendix~\ref{app:exact-capacity} supplies tie rules, exact rational arithmetic
conditional on represented float64 coefficients, and checks showing that
zero exclusions preserve the reported bounds. It also verifies original
fitted outcomes. Calibration paths and label-informed optima are established
tools \citep{chao2016generalized,lindauer2019competitions}; here complete-path
optimization tests reference recovery.

\begin{figure}[t]
\centering
\includegraphics[width=\linewidth]{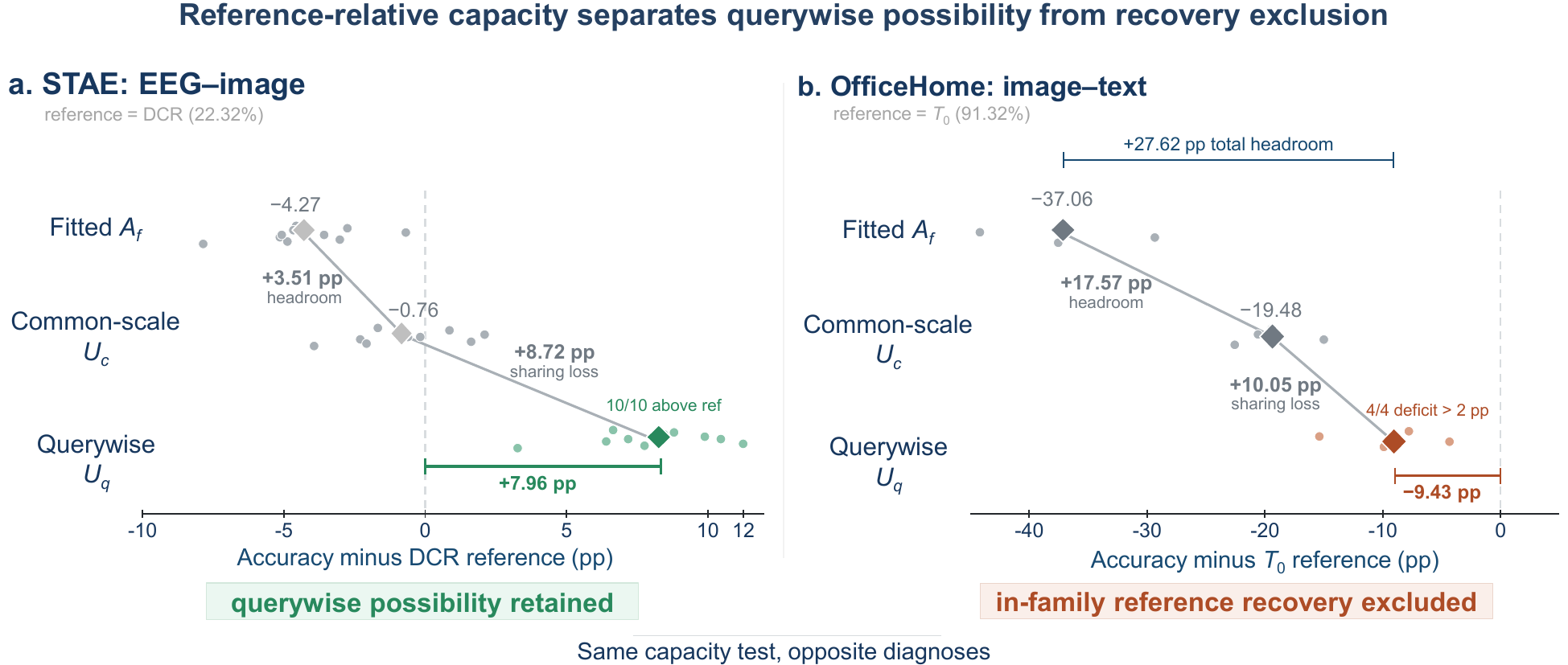}
\caption{\textbf{Reference-relative capacity separates querywise attainability
from recovery exclusion.}
Accuracy is relative to each unit's reference: DCR for STAE and unmodified
$T_0$ for OfficeHome. Points are people or target routes; diamonds are means.
Panel scales differ. $A_f$ is the source-scaled ridge accuracy in STAE and
the geometry-selected accuracy in OfficeHome. Both capacities are label-informed maxima:
$U_c$ uses one common scale per map/panel; $U_q$ permits one per query.
\textbf{(a) STAE.} Common-scale headroom $U_c-A_f$ is 3.51 percentage
points and the sharing gap $U_q-U_c$ is 8.72. Mean $U_q$ exceeds DCR by
7.96 points, with a surplus in all ten people.
\textbf{(b) OfficeHome.} Internal headroom $U_q-A_f$ is 27.62 points,
yet $U_q$ remains 9.43 points below $T_0$. All four routes have deficits above
2 points, excluding reference recovery on these fixed positive-scale paths. Differences use unrounded means.}
\label{fig:path-capacity}
\end{figure}

Let $A_f$ be fitted-rule accuracy using a scale in $\mathcal A$ and the
same weights. The nested constraints give $A_f\le U_c\le U_q\le1$ and

\begin{equation}
 1-A_f=\underbrace{(1-U_q)}_{\text{unreachability}}
 +\underbrace{(U_q-U_c)}_{\text{sharing loss}}
 +\underbrace{(U_c-A_f)}_{\text{fitted-rule headroom}}.
 \label{eq:capacity-decomposition}
\end{equation}
The terms are, respectively, query weight unreachable at any scale,
capacity lost by sharing a scale, and improvement available above the
fitted rule. All are nonnegative: this is exact accounting, not causal
mechanism attribution. For external accuracy $A_{\rm ref}$ on the same
queries, candidates, scores and weights,

\begin{equation}
 A_{\rm ref}-A_f=(U_c-A_f)+(U_q-U_c)+(A_{\rm ref}-U_q).
 \label{eq:reference-gap-accounting}
\end{equation}
The last term is signed: positive for residual shortfall and negative
for querywise surplus. The reference need not lie on the fixed path.
If $U_q<A_{\rm ref}$, no positive scale choices recover the reference,
even with a separate label-informed choice per query. If
$U_q\ge A_{\rm ref}$, such recovery is attainable on this panel; this
establishes neither common-scale recovery nor a learnable selector.
Fixed-weight aggregation preserves nesting; claims about every unit use
unitwise comparisons. Appendix~\ref{app:capacity-inference} formalizes the
inference boundary.

\subsection{STAE reaches the reference only under the querywise bound}

The original 450 STAE fits retain all source scalars, means and 200-way
galleries. Excluded accuracy is 18.05\% for the fitted rule, 21.56\% for
$U_c$ and 30.28\% for $U_q$, against DCR's 22.32\%.
The querywise surplus is positive in all ten people
(Figure~\ref{fig:path-capacity}); $U_q$ also exceeds $T_1$'s 23.56\%.
Of the fitted rule's 4.27-point DCR deficit, 3.51 points are common-scale
headroom. The residual 0.76-point common deficit excludes recovery at this
cohort mean, with seven people below DCR and three above. It misses the
prespecified practical screen of 2 points and eight people, so it does not
establish a stable need for query adaptation. The included sharing gap is
also 8.70 points. Both groups thus show a gap. A narrow interval of winning
scales earns the same querywise credit as a wide interval. The bound says
nothing about how reliably a predictor can find such an interval.

\subsection{Family exclusion: OfficeHome cannot close the deficit}
\label{sec:office-capacity}

Source geometry selected a correction on all four OfficeHome routes;
source-task validation and the best tested action chosen with target labels
both selected unmodified $T_0$. All routes pass reference-accuracy and
mismatched-pair competence controls (Appendix~\ref{app:protocol}).
The full positive range was declared before new capacity outcomes, keeping
maps, means, galleries and class/domain weights fixed. The fitted partial
polar maps act on a 44-dimensional subspace in 512 dimensions. This restriction
limits the directions available to rescaling. Rank alone does not determine
which candidates win along a path.

Mean target accuracy is 54.26\% fitted, 71.84\% common, 81.89\% querywise
and 91.32\% for $T_0$. Common headroom is 17.57 points and the sharing gap
10.05; each exceeds 2 points on every route. Despite 27.62 points of internal
headroom, the reference deficit is 9.43 points, exceeding 2 points on all
four routes (range 4.42--15.46; Figure~\ref{fig:path-capacity}).
The original fitting range $[0.5,2]$ gives a smaller 2.03-point sharing gap;
the 10.05-point gap concerns all $\alpha>0$
(Appendix~\ref{app:exact-capacity}). A map preserving the complementary
subspace would generate different paths and require a separate calculation.

\paragraph{What capacity adds to task selection.}

Source-task validation already selects $T_0$ from the tested fitted actions.
The complete calculation additionally rules out reference recovery by any
positive-scale choice on these OfficeHome paths, including untested scales.
Recovering the reference from these corrected outputs therefore requires
a change beyond scale. Retaining $T_0$ is already supported by task
validation; STAE, in contrast, retains querywise recovery capacity.

\subsection{Supporting recurrence of positive capacity}
\label{sec:capacity-prediction}

A source querywise surplus of at least 2 points forecasts target retention;
a shortfall of at least 2 predicts insufficiency, and intermediate values
abstain. On historically analyzed UoB, forecasts preceded the new capacity
endpoint: all 46 routes retain querywise capacity, including 39 where the
source-common forecast differs (24 negative, 15 abstentions).
Mean target surplus is 16.36 points over DCR
(Appendix~\ref{app:capacity-retention}). The unchanged forecast preceded
any PKU access. Interim results from the first 15 participants (pilot, underpowered) show retained capacity,
with a 17.16-point mean surplus and all 39 disagreements supported per person.
Always predicting retention ties on both cohorts. PKU mean common capacity
also exceeds DCR (17.07\% versus 15.41\%), so these results establish neither
state discrimination nor a need for query adaptation. Full forecast rules,
results and interim history appear in Appendix~\ref{app:forecasts}.

\section{Supporting Diagnosis: From Scores to Actual Order}
\label{sec:things}
\label{sec:reserve}

Supporting score analyses motivate evaluating candidate order directly
(Appendix~\ref{app:score-to-order}). A retrospective THINGS source comparison
adds a source-fitted scale to Procrustes on fixed retrieval panels.
Similarity to the correct answer increases, but mean retrieval rank worsens.
The predicted average rank harm
across three prespecified intermediate scales does not occur. A later test
uses 654 concepts with prior geometry exposure but withheld retrieval
outcomes. In all ten people, pairs where the answer initially leads by a
small score gap reverse order more often than pairs with a large gap.
These results support direct task evaluation; they do not establish a
common mechanism for the two repair findings in
Sections~\ref{sec:repair-transfer} and~\ref{sec:capacity}.

\section{Research Consequences and Scope}
\label{sec:interpretation}

\paragraph{Matched gains identify the stronger tested repair.}
A gain shared by both roles can be small in their contrast yet useful within
each role. THINGS directly measures the cost of using across-role attribution
for excluded-role repair choice. Its radius advantage does not recur at the
UoB mean, delimiting transfer under that study's task and fitting conditions.

\paragraph{Complete capacity identifies what scale cannot repair.}
OfficeHome's deficit requires a change beyond scale on the fixed paths;
it does not prescribe another correction. Task validation already supports
retaining $T_0$. STAE instead retains querywise capacity above DCR, leaving
an explicit unresolved step: realizing it without evaluation labels.
Capacity alone establishes neither selector accuracy nor value from search.

\paragraph{Scope follows the tested information conditions.}
Positive capacity recurs in UoB and preliminary PKU results; OfficeHome
provides the complementary exclusion case across four overlapping routes.
These outcomes span EEG--image and image--text retrieval, each conditional
on its map, reference and scale constraints. Component gains concern
encoder-seen concepts held out from map fitting. In a separate THINGS test
holding out both people and concepts from encoder training, $T_2$
(Procrustes with a source-fitted scale) worsens mean rank relative to DCR.
The original UoB task study also favors centering
(Appendices~\ref{app:protocol} and~\ref{app:joint-transfer}). Thus geometric
correction can harm retrieval under these conditions; the component gains'
extension to joint subject and concept holdout remains unestablished.
\label{sec:things-target}

\section{Conclusion}
\label{sec:conclusion}

A repair that helps two groups by similar amounts contributes little to
the difference between them. In THINGS-EEG2, attributing the loss within
the excluded group and measuring replacement gains both favor radius.
Across three additional training seeds, the mean advantage of replacing
radius over direction was 3.04 percentage points. Its absence at the UoB
cohort mean makes a direct comparison important in a new setting.
For a fixed map, the maximum over positive scales answers a separate question.
Even a label-informed common scale per panel falls short of the mean
reference on both STAE and OfficeHome. Choosing scales query by query with
the answers in hand closes the gap only on STAE. On the four OfficeHome
routes, further scale tuning alone cannot recover the original accuracy.

\subsection*{AI use statement}
Generative AI tools assisted in refining hypotheses and the conceptual framework, developing and checking mathematical claims and proofs, designing experiments, implementing and debugging methods and preprocessing pipelines, and interpreting results. They also assisted literature retrieval and reference checking, manuscript drafting and translation, language editing, figure preparation, and internal critical review. The authors made the research decisions and take responsibility for the final text, analyses, claims, references, code, and figures.

\subsection*{Ethics statement}
The work analyzes previously collected human neural data under their documented
access and data-use terms. It involves no new recruitment and makes no clinical
or individual-level deployment claim. Results include cohort summaries
and pseudonymous participant-level measurements.

\subsection*{Reproducibility statement}
Appendix~\ref{app:protocol} specifies fitting, information permissions and
uncertainty limits. Appendices~\ref{app:matched-membership}--\ref{app:forecasts}
provide component controls, exact capacity calculations, numerical checks
and forecast results. Appendices~\ref{app:score-full}--\ref{app:joint-transfer}
report supporting predictions and transfer boundaries.
We recomputed the additional TSconv comparisons from saved per-query ranks.
For STAE we reoptimized saved winning intervals. The OfficeHome checks
use saved capacities and class counts. They do not independently reconstruct
the interval boundaries from image features. This preprint does not distribute
raw recordings, checkpoints or executable training pipelines.

\clearpage
\appendix

\section*{Appendix guide}
The appendices answer six questions needed to interpret the main results:
what information each study uses (Appendix~\ref{app:protocol}); whether the
component contrast survives its controls (Appendix~\ref{app:matched-membership});
how complete scale capacity is computed and interpreted
(Appendix~\ref{app:exact-capacity}); what the capacity forecasts establish
(Appendix~\ref{app:forecasts}); which score-based predictions succeed or fail
(Appendix~\ref{app:score-full}); and where retrieval gains do not transfer
(Appendix~\ref{app:joint-transfer}).

\section{Experimental information contracts}
\label{app:protocol}

The main studies use THINGS-EEG2 \citep{gifford2022things}, Cogitate
\citep{cogitate2025,liu2026cogitate}, and OfficeHome
\citep{venkateswara2017officehome}. Source means fitting or validation data;
target means the data used for transfer evaluation. In this paper,
``frozen'' and ``prespecified'' mean recorded before the named endpoint was
computed; they do not claim public preregistration or absence of earlier
related-data exposure. Table~\ref{tab:evidence-contracts} distinguishes these
study-specific timing conditions.

\paragraph{Target information and fit identity.}
The supporting source score analyses use historically exposed checkpoints.
The separate joint-holdout THINGS test uses source-only encoders and
fixed source maps and scales. Its unlabeled target centering uses the full 200-query panel;
the same panel is evaluated, making that contract transductive. Class,
checkpoint, and scale choices do not use target labels or retrieval outcomes.
The source score results and the joint-holdout result condition on
different encoders and fits; they are not a paired membership comparison.

\paragraph{OfficeHome support.}
The fixed encoder is OpenCLIP ViT-B-32 with the OpenAI pretrained weights.
Each route uses 45 fit classes and disjoint ten-class source-task and
target-task roles. Centered text anchors have rank 44 in 512 dimensions.
The partial-polar map acts only on the rank-44 subspace supported by
the fitting anchors and discards the other 468 directions. No arbitrary
orthogonal completion supplies information in those directions.

\paragraph{Fitting and selection in THINGS.}
For each of ten historical representation routes, the outer subject is absent
from its fitting-data pool. Of the remaining nine subjects, one evaluates
transport and eight supply fit anchors. Five deterministic concept folds
cross this split. Each evaluation subject therefore contributes $9\times5=45$
contexts. This is transport cross-fitting on a frozen representation; it does
not make the historical encoder an independent fit for every evaluation subject.
Per-subject DCR centroids use the context's fit concepts; the normalized
eight-subject mean gives each fit-concept neural anchor. Let $X$ and $Y$ contain paired, centered neural and visual anchors as
rows, after the fixed normalization step. Write their cross-covariance
singular value decomposition as $X^\top Y=U\Sigma V^\top$, where $U,V$
contain singular vectors and $\Sigma$ contains singular values. Then
the Procrustes map is $R=UV^\top$, minimizing $\|XR-Y\|_F^2$ over orthogonal maps
($R^\top R=I$, where $I$ is the identity matrix).
The subscript $F$ denotes the Frobenius norm; its inner product sums
elementwise products. With mapped anchors $Q=XR$, the scale is
$\hat\alpha=\operatorname{clip}(\langle Q,Y\rangle_F/\|Q\|_F^2,.5,2)$.
Here $\operatorname{clip}$ restricts the fitted value to $[.5,2]$.
These least-squares objectives differ from held-out angular evaluation.
Matrix fitting uses row vectors; query formulas use the equivalent column
form $R^\top x$.

\paragraph{Training variation and reuse.}
The historical source study uses a seed-42 TSconv EEG encoder and
ResNet-50 (RN50) visual backbone;
checkpoint exposure limits its evidence to the stated source/forensic role.
The preselected follow-up representations are the paired STAE and TSconv source-only
retraining routes: seed 42, 150 epochs, batch size 1024, AdamW with learning
rate and weight decay $10^{-4}$, and final-epoch-only checkpoint selection.
The terminal THINGS experiment reuses the paired TSconv final checkpoints.
Cogitate uses separate seed-42 TSconv/RN50 LOSO fits with the same epoch,
batch and AdamW settings, a tenfold learning-rate reduction every 50 epochs,
and deterministic
source-subject/category/relevance balancing. Table~\ref{tab:seeds} adds
a separate check across training seeds for the TSconv component comparison.
This check does not cover the source-scalar rule, the capacity experiments
or the other cohorts.

Paired retraining and Cogitate reuse a historical hard mean-average-precision (mAP) term computed
through sorting and discrete label matches. This term supplies no gradient
to the similarity scores; the remaining differentiable terms train the model.
The reported results concern these actual checkpoints and do not establish
behavior under a differentiable ranking-loss replacement.

\paragraph{OfficeHome competence controls.}
OfficeHome requires target $T_0$ mean normalized rank utility at least $.55$ and top-1 accuracy at least $.15$.
For answer rank $R_i$ and gallery size $K=10$, query rank utility is
$U_i=1-(R_i-1)/(K-1)$. These screens are above random values $.5$ and $.1$. The four observed utilities
are $.982989,.944792,.991980,.997060$ and top-1 values
$.898794,.811246,.962634,.980156$ (Art, Clipart, Product, Real World).
The wrong-correspondence map must not match or exceed the semantic fit on
both held-out source geometry and task utility. The source best nonzero task
arm is $T_1$ in all routes, whereas geometry selects $T_2$ for Clipart and
$T_1$ otherwise. On target panels, the mean normalized-rank-utility advantage of $T_0$ is
$.257790$ over the best nonzero arm and $.264227$ over the geometry-selected arm.
Their difference is entirely the Clipart action contrast.

\paragraph{Uncertainty under shared source fits.}
Normalized mean rank averages $(R_i-1)/(K-1)$; lower values are better.
The primary empirical object is the mean contrast across the observed
physical subjects, conditional on the saved representations and transport
fits. Subject-level aggregation prevents pair/context pseudoreplication;
it does not make these estimates independent. The reserve study's 10,000-draw percentile
bootstrap uses PCG64 seed 2026090413, resampling ten fixed subject summaries
with replacement; no training or transport fitting is repeated. The nominal
$2^{-10}$ sign probability assumes independent Bernoulli-$.5$ null signs.
Neither calculation establishes new-population coverage under arbitrary
shared-fit dependence. We retain the recorded numerical summaries
but interpret their intervals as fixed-summary resampling ranges, not
population-calibrated confidence guarantees. Such overlap is a known obstacle
to naive cross-validation uncertainty \citep{bengio2004variance}; that work
does not provide a correction specific to our design. A valid pipeline-level
interval would require a justified dependence model or independently sampled
cohorts with refitting. Deleting saved blocks cannot reproduce either.

\paragraph{Validation scope.}
Separately implemented checks verify artifact identity and aggregation
at their declared scopes. In particular, the prospective representation/path
and reserve validators reconstruct persisted context-to-subject statistics,
identities and decisions; they do not perform a second raw-source transport
replay. The reserve validator additionally has an independently implemented
context reference fixture. These implementation checks do not provide independent
population replication.

\section{Matched encoder-membership and map contrasts}
\label{app:matched-membership}

The initial TSconv study (seed 42) uses ten fixed, final-epoch LOSO
encoders and their 1,654 training concepts. Each of 450 contexts compares an
encoder-training-included person and the encoder-excluded person under the
same checkpoint, source-fitted maps, and 200-way gallery. Neither evaluated
person enters the eight-person transport fit; evaluation concepts are also
excluded from that fit. The excluded person's unlabeled fit-concept support
supplies the DCR centroid. Concepts were seen by the encoder on other people:
this is not the sealed joint unseen-subject/unseen-concept test. Each physical
person contributes 45 contexts per role, averaged separately before equal-person
aggregation; shared encoders and fits prevent treating contexts as independent.

For the centered fitting-anchor matrix $X_c$, ordinary affine ridge uses $\lambda=c\,\mathrm{tr}(X_c^\top X_c)/768$,
$c\in\{.001,.01,.1,1,10\}$, where $\mathrm{tr}$ sums diagonal entries and 768 is the output dimension.
Inner validation holds out one of the eight fitting people and 200 fitting
concepts, selecting accuracy with ties favoring larger $c$ before refitting
on all eight people. The later one-standard-error-style rule chooses the largest $c$
within $\sqrt{p_*(1-p_*)/200}$ of the best inner accuracy $p_*$; this is a
selection heuristic, not a population uncertainty estimate.
Here T1 denotes the Procrustes arm $T_1$. Ridge's top-1 accuracy exceeds T1 on
encoder-included people (60.54\% versus 57.08\%), but falls below T1 on
excluded people (24.73\% versus 29.07\%). Excluded-role DCR is 22.40\%:
T1 and ridge gains are respectively 6.67 and 2.33 percentage points, positive
in $10/10$ and $8/10$ people. The prespecified map-by-role interaction is
7.81 points, positive $10/10$; individual method-preference reversal occurs
in $7/10$, not $10/10$. A subsequent source-only one-standard-error-style ridge
selector improves excluded accuracy by only 0.14 points ($5/10$), while
reducing included accuracy by 1.77 points ($10/10$). This rejects that fixed
repair, not every regularization explanation.

Removing only the fitted visual-mean add-back from both original maps gives
the following exact accounting of their accuracy difference. All values are
percentage points; the final column is included minus excluded.
\begin{center}
\small
\begin{tabular}{lrrr}
\toprule
Ridge minus T1 & Included & Excluded & Difference \\
\midrule
Without add-back & $+10.27$ & $+2.22$ & $+8.06$ \\
Differential add-back effect & $-6.81$ & $-6.56$ & $-0.25$ \\
Complete maps & $+3.46$ & $-4.35$ & $+7.81$ \\
\bottomrule
\end{tabular}
\end{center}

Without add-back, ridge wins in $10/10$ people in each role, with no individual
preference reversals. The interaction therefore persists while the preference
reversal disappears. Adding the center benefits T1 relative to ridge by
similarly sized amounts in both roles, exceeding only the smaller excluded-role
ridge advantage. A component may nearly cancel from the interaction yet decide
the winner in one role. This is controlled functional accounting, not unique
causal mediation, evidence that the center is irrelevant, or a novel theorem.
Removing it also harms absolute accuracy and is not a proposed repair.

To localize this effect further, a subsequent fixed counterfactual writes the nonzero centered Procrustes and ridge outputs as
$h_T=r_Tu_T$ and $h_R=r_Ru_R$. Their lengths are $r_T,r_R$ and their unit
directions are $u_T,u_R$. It exchanges only the lengths before adding the
shared fitted visual mean $\mu$. Fits, ridge regularization,
directions, and galleries remain unchanged. The table includes the fitting-data scalar $s$ from
Equation~\eqref{eq:source-repair}. Let $t,r,a,b$ denote the accuracies of
its first four rows, respectively, within each role:
\begin{center}
\small
\begin{tabular}{lrr}
\toprule
Prediction before normalization & Included (\%) & Excluded (\%) \\
\midrule
$r_Tu_T+\mu$ (T1) & 57.08 & 29.07 \\
$r_Ru_R+\mu$ (ridge) & 60.54 & 24.73 \\
$r_Tu_R+\mu$ & 65.11 & 29.16 \\
$r_Ru_T+\mu$ & 55.11 & 25.70 \\
$s h_R+\mu$ (source-fixed) & 65.15 & 29.04 \\
\bottomrule
\end{tabular}
\end{center}
Replacing ridge's radius improves excluded accuracy by 4.43 points and
included accuracy by 4.57 points, both in $10/10$ people. The reverse exchange
reduces excluded T1 accuracy by 3.37 points, also $10/10$. Thus the disadvantage
can be transferred by radius exchange, and its top-1 recovery does not require
a source-accuracy sacrifice. The recovering hybrid differs from excluded T1
by only $+0.08$ points, with five positive and five negative people; $8/10$
meet the prespecified lower bound of $-1$ point. This is practical deficit
closure under that screen, not statistical equivalence or superiority.
Normalized mean rank remains worse than T1 (0.04515 versus 0.03988).
These query-specific diagnostic exchanges alone do not establish a deployable
calibration rule or a novel normalization operator.

\paragraph{Dependence on intervention order.}
We next test whether the attribution ranking depends on which component
receives credit first. The attributed contrast is
$J=(r-t)_{\rm included}-(r-t)_{\rm excluded}$, the change in the
ridge--$T_1$ accuracy gap between roles. Within each role, start from $T_1$
and replace its two components with ridge's. The direction-first path
$t\to a\to r$ assigns direction and radius contributions
$(D_1,R_1)=(a-t,r-a)$; the radius-first path $t\to b\to r$ assigns
$(D_0,R_0)=(r-b,b-t)$. Let $w\in[0,1]$ be the weight on the direction-first
allocation. The mixed within-role contributions are
$D(w)=(1-w)D_0+wD_1$ and $R(w)=(1-w)R_0+wR_1$, with
$D(w)+R(w)=r-t$. Using the same $w$ in both roles gives
\[
 J_D(w)=D_{\rm included}(w)-D_{\rm excluded}(w),\qquad
 J_R(w)=R_{\rm included}(w)-R_{\rm excluded}(w).
\]
These signed interaction contributions satisfy $J_D(w)+J_R(w)=J$.

The two dominance checks are
\[
 J_D(w)>|J_R(w)|,\qquad
 -R_{\rm excluded}(w)>|D_{\rm excluded}(w)|.
\]
The first requires a positive direction contribution larger than the radius
contribution in magnitude; the second requires a negative radius contribution
larger in magnitude than the direction contribution. Every contribution is
affine in $w$ (a constant plus a term proportional to $w$). Each magnitude
inequality is equivalent to two signed affine inequalities, so checking
$w=0$ and $w=1$ establishes it for every common weight. The direct repair difference $a-b$
is independent of this credit allocation.

At cohort means, direction's role
interaction ranges from 6.4011 to 7.9478 points, versus $-0.1400$ to 1.4067
for radius. Excluded direction contributions range from $-0.9711$ to
$+0.0833$, versus $-4.4289$ to $-3.3744$ for radius. Direction dominates
interaction magnitude and radius dominates excluded-loss magnitude throughout.
The first property holds for all weights in $10/10$ people; both jointly
hold in $8/10$. This is a bound over these common path mixtures, not all
attribution schemes or uniquely identified causal shares.

Directly comparing repairs on ridge, radius replacement gives $a-r=4.4289$
excluded points, versus $b-r=0.9711$ for direction replacement. Their
3.4578-point difference is positive in $10/10$ people; the included difference
is 9.9989 points, also $10/10$. These paired consequences require no attribution
allocation. They are retrospective consequences of the original four arms,
not independent replication or prospective policy regret. The general
distinction between attribution importance and outcome-changing interventions
already appears in recourse research \citep{mothilal2021unifying}; the present
result concerns these matched retrieval maps and their subsequent repair test.

A control uses the single source scale $s$ from Equation~\eqref{eq:source-repair},
estimated across all eight fitting people and their fitting concepts. Neither evaluation person
nor outer task concepts enter this calibration. Applying $s h_R+\mu$ improves
excluded ridge accuracy by 4.32 points and included accuracy by 4.61 points,
both $10/10$. Its differences from the querywise hybrid are $-0.11$ and
$+0.04$ points respectively, passing the prespecified $-1$-point mean and
$8/10$-person preservation screens in both roles. Source scalars range from
1.52 to 2.08 across fits; no query-dependent scale or scale grid is used.
Excluded normalized mean rank remains worse than T1 (0.04549 versus 0.03988).
The rule was motivated by outcomes on this exposed TSconv cohort, although
its coefficients use source data only. It supports a simple source-fixed
account of the top-1 recovery within this contract, not a novel scaling
operator or independent confirmation of generalization.

The next experiment froze the complete source-fitting, ridge-selection and
scalar rule for the second preselected EEG architecture, STAE, before its
new rule outcomes. All 450 contexts completed; the saved-rank scalar check had
zero error. Table~\ref{tab:source-fixed-scalar} gives all four arms. Excluded/included
improvements over ridge are 4.2800/10.5811 points, each positive $10/10$;
competence and source preservation pass. Scaled ridge gains over DCR are
$-4.2678/+5.5100$ points respectively, with all ten signs agreeing in each
role. Thus the prespecified gain over ridge recurs, while the planned
excluded-role gain over DCR does not. Excluded normalized
mean rank is 0.09085, worse than DCR 0.05526 and T1 0.05821. Source-selected
$c=.1$ in 442 contexts and $.01$ in 8; scalars range from 1.32727 to 1.60123.
The primary material-improvement screen requires mean gain at least 2 points
and positive gain in at least 8 people. Source preservation permits at most
1 point loss in the mean and requires at least 8 people above that lower bound;
excluded DCR competence requires 2.5\% accuracy in at least 8 people.

Original STAE ridge loses to T1 in both roles in all ten people, so it does
not reproduce TSconv's original preference reversal. After scaling, it wins
on included people in $9/10$ and loses excluded in $10/10$. This latter reversal
is a descriptive companion, not an additional prospective prediction. The
original/scaled interactions are 3.9556/10.2567 points. The similar excluded
correction means in TSconv/STAE (4.3156/4.2800 points) are not an established
effect equivalence. In particular, partial recovery of a large initial
deficit remains compatible with harm relative to fallback.

These studies use an exposed cohort and differ in checkpoint across a person's
roles; they identify neither a causal membership effect nor independent-population
scope. Source-effective ordinary maps, beneficial excluded-subject action on
encoder-seen concepts, and unresolved joint-shift utility must remain separate.
The fixed interventions deepen diagnosis and support source-derived recovery
within this contract, without establishing a new method or predictive validity
under independent-population or joint subject--concept shift.

\paragraph{A different-cohort radius prediction and functional control.}
A distinct UoB TSconv encoder was trained on 23 people (seed 42,
150 epochs, final checkpoint). On 11 other source people we fit maps,
select ridge regularization and compute
the same log-radius scalar, then evaluate 12 other people.
This historically exposed cohort uses 240 stimulus--orientation identities
shared across roles and 20-way category--orientation galleries. Each query
averages its available cached neural vectors before normalization and source
centering. A metadata-only amendment, frozen before new outcomes, retains
all observed identities and all people: 2,629 source and 2,858 evaluation
queries. People receive equal weight, with equal observed-query weights within
person. This is a distinct task and instrument, not an exact THINGS replication
or an unseen-concept test. Source selection gives ridge $c=1$ and scalar 3.1493;
the Procrustes reference uses its identified rank-239 partial-polar operator,
without arbitrary null-space completion.

Mean evaluation accuracy is 7.276\% for DCR, 7.730\% for T1, 6.649\% for ridge
and 6.579\% for scaled ridge. The fixed-scalar improvement prediction fails:
$-0.070$ points, with five positive, five negative and two tied people. A
subsequent prespecified control holds these maps and queries fixed and
exchanges radii bidirectionally. Ridge direction with T1 radius gives
6.545\% accuracy, a $-0.103$-point change from ridge (four positive, six negative,
two tied). The reverse exchange gives 6.403\%, a 1.327-point loss from T1
(eight positive losses, two negative, two tied). Neither passes its separate
screen of mean effect at least 2 points and positive effect in at least ten
people. All 11,432 original comparator ranks match exactly.

Rank sensitivity remains: the forward exchange improves normalized mean
rank by .00932 in nine people, and the reverse worsens it by .02035 in all
twelve. These companions do not replace the frozen top-1 prediction. Thus
this task does not reproduce THINGS' top-1 radius recovery, even when the
fixed scalar is replaced by query-specific exchange. Modest competence
(best 7.73\% against 5\% chance), shared fitting, prior exposure and protocol
differences limit broader mechanism or population conclusions.

\paragraph{Matched-role UoB test of the interaction/repair prediction.}
A separate frozen test uses the existing 46 leave-one-person-out encoders,
one cyclically assigned encoder-included evaluator per route, and 44 fitting
people excluding both evaluators. Two identity-disjoint halves each contain
120 stimulus--orientation identities; galleries contain ten candidates within
category and orientation. Transport fits and evaluation identities are disjoint,
but identities are encoder-seen and the cohort is historically exposed.
Per-person centering uses only fitting-identity support. Ridge selection uses
the original five-value source-only grid, and T1 uses the identified rank-119
partial-polar operator. Each physical person's observed queries are pooled
across the two folds before equal-person aggregation; each role contains
10,965 observed query positions. This tests the same component-intervention
estimands under a different task contract, not an exact full-rank, 200-way
THINGS replication or an identified population cause.

\begin{center}
\small
\begin{tabular}{lrr}
\toprule
Matched UoB arm & Included (\%) & Excluded (\%)\\
\midrule
DCR &24.094&16.478\\
T1 &20.941&16.597\\
Ridge &17.467&13.864\\
Ridge direction, T1 radius &19.699&14.858\\
T1 direction, ridge radius &18.589&15.075\\
\bottomrule
\end{tabular}
\end{center}

The frozen direction-interaction/radius-deficit conjunction fails at the cohort
mean and holds in $0/46$ people. Across the two allocation orders, direction's
interaction term ranges from $+0.088$ to $+0.498$ points and radius's from
$-1.238$ to $-0.829$; the total interaction is $-0.741$ points. Excluded
radius replacement improves ridge by 0.994 points, but direction replacement
improves it by 1.211: their difference is $-0.217$ points (21 positive, 23
negative, two tied). Included radius improvement is 2.233 points, retained as
secondary evidence. DCR and T1 exceed 10\% chance in all 46 excluded people;
this is a valid failed prediction, not a no-signal instrument. The bounded
THINGS finding is preserved without assuming its component ordering transfers.

\section{Complete positive-scale capacity: STAE and OfficeHome}
\label{app:exact-capacity}

\paragraph{Exact positive-scale capability on the fixed STAE maps.}
The earlier STAE rule's failure does not establish that every positive scale
fails. A subsequent discovery fixes its original 450 contexts, ridge fits,
source scalars and galleries and considers $q_i(\alpha)=\mu+\alpha h_i$,
$\alpha>0$, for centered ridge output $h_i$. Use the legal domains
$\mathcal A_i$ and $\mathcal A$ from Section~\ref{sec:capacity}.
For unit candidates, query $i$ with correct candidate index $c_i$ wins at
$\alpha\in\mathcal A_i$ exactly when
\[
 \alpha h_i^\top(y_{c_i}-y_j)+\mu^\top(y_{c_i}-y_j)\geq0
 \quad\text{for all }j\ne c_i,
\]
with strict inequality for competitors $j<c_i$ in the stable tie order.
The inequalities alone define an interval. Its intersection with
$\mathcal A_i$ is the legal winning set $I_i$, which can be split by an
excluded zero-output point. We compute represented float64 slope/intercept
coefficients, then use exact rational differences and comparisons.
We intersect the candidate constraints for each query before sorting the
finite winning-interval endpoints and all zero-output scales. Inside each
open segment no query enters or leaves its winning set, even if a redundant
inequality changes sign. We evaluate the open segments, legal endpoints and the
unbounded segment. The shared maximum excludes every scale outside
$\mathcal A$; querywise attainability tests $I_i\ne\varnothing$.
Original ridge and source-scalar correctness match saved outcomes in all
360,000 comparisons across both roles.

Each context has 200 equally weighted queries. We use $U_c,U_q$ and
fitted-rule accuracy $A_f$ exactly as defined in Section~\ref{sec:capacity}.
The common optimum is separate for each map and role and uses evaluation
labels; it is more privileged than the source-fitted scalar.
Averaging the original 45 contexts
per physical person in each role gives:

\begin{center}
\small
\begin{tabular}{lrr}
\toprule
Fixed STAE capability & Included (\%) & Excluded (\%)\\
\midrule
DCR &66.528&22.320\\
Original ridge &61.457&13.772\\
Source-fixed scalar &72.038&18.052\\
$U_c$ &75.268&21.564\\
$U_q$ &83.964&30.283\\
\bottomrule
\end{tabular}
\end{center}

Excluded $U_c$ falls below DCR by 0.756 points, with seven negative
and three positive person differences. This misses the frozen material/stable
deficit screen of 2 points and eight negative people. Nevertheless,
$U_q-U_c=8.719$ points and $U_q-\mathrm{DCR}
=7.963$ points are positive in all ten people. The sharing gap passes its
separate 2-point/eight-person screen; included sharing loss is also 8.697
points, so this does not identify an excluded-specific mechanism. The original
4.268-point source-rule deficit comprises 3.512 points below the common
oracle and a residual 0.756-point class deficit. Thus the finite-rule loss
cannot be attributed wholly to shared-scale insufficiency. The query oracle
uses the answer to identify a legal winning set: its advantage is available
capacity, not a learned adaptive rule or evidence of source-only attainability.
This STAE result alone supplies no new population or cross-application evidence.

\paragraph{Why zero-output exclusions leave the STAE bounds unchanged.}
The saved records contain 180,000 query intervals across 900 map/role panels.
Every nonempty interval contains an open segment; none consists of one scale.
In all 900 panels, the saved common optimum also holds on an open segment
adjacent to its stored witness. Each affine path is nonzero at the fitted
scale and can vanish at most once. Removing finitely many such scales from an open
segment leaves legal points. Hence each previously reachable query remains
reachable, even if scales must belong to $\mathcal A$, and each common
optimum remains attainable. Exclusion cannot increase either capacity,
so both reported values are unchanged. This argument uses the saved interval
geometry; it does not assert that every STAE path is nonzero at every scale.

\paragraph{Cross-application capability test on OfficeHome.}
A subsequently frozen discovery applies the same nested capability functional
to the original four OfficeHome maps and 45/10/10 class roles, without refitting
or feature extraction. Here $\mu$ is the saved fit-text mean and
$h_i=R^\top(\operatorname{norm}(x_i)-\mu_x)$. Here $x_i$ is the image
embedding, $\mu_x$ the fitted mean of normalized image anchors, and $R$
the fitted rank-44 partial-polar map in row-vector convention. This map
is fixed for every scale. Candidates are the original ten unit text anchors.
OfficeHome's original top-1 counts a correct co-maximizer, so all interval
inequalities are closed, unlike STAE's stable-first tie rule. The saved minimum
output norm over the tested positive rays is $0.8889207369817566>0$.
Thus $\mathcal A_i=\mathcal A=(0,\infty)$ on these panels, and no scale is
removed by the nonzero condition. Exact rational comparison conditions on
the represented float64 score coefficients as above.

Each route's target panel has one held-out domain; its source panel contains
the three remaining domains. Let $D$ be the number of panel domains and
$n_{d,c}$ the image count for domain $d$ and class $c$. We preserve weights
$w_i=1/(D\cdot10\cdot n_{d,c})$ and require one common scale across the
complete panel. Thus
$U_c=\max_{\alpha\in\mathcal A}\sum_iw_i\mathbf1\{\alpha\in I_i\}$ and
$U_q=\sum_iw_i\mathbf1\{I_i\ne\varnothing\}$.
Fitted accuracy $A_f$ is that of the previously recorded source-geometry action:
$T_1$ in Art/Product/Real World and $T_2$ in Clipart. It is not the source-task
selector, which already chose $T_0$ in all routes. Here $T_0$ is the unmodified
normalized image embedding and generally lies outside the fixed-map ray.

\begin{center}
\small
\begin{tabular}{lrrrr}
\toprule
Held-out domain & $A_f$ & $U_c$ & $U_q$ & $T_0$\\
\midrule
Art &52.975&70.343&82.015&89.879\\
Clipart &36.853&60.457&65.664&81.125\\
Product &66.838&81.182&91.846&96.263\\
Real World &60.393&75.373&88.031&98.016\\
\midrule
Target macro &54.265&71.839&81.889&91.321\\
Source macro &32.747&56.650&67.060&89.073\\
\bottomrule
\end{tabular}
\end{center}

Values are class/domain-balanced top-1 percentages. Across target routes,
fitted-rule headroom averages 17.574 points and sharing loss 10.050 points.
Each exceeds 2 points in 4/4 routes, passing the frozen mean/three-route rule.
The error components are 18.111 points unreachable, 10.050 sharing loss and
17.574 headroom; they sum to 45.735 points of $A_f$ error, not causal fractions.
Querywise oracle scaling remains 9.432 points below $T_0$, with route deficits
4.417--15.461 points, passing the separately frozen reference-deficit test.
Thus large calibration headroom coexists with insufficient capability even
after removing the requirement to share a scale. This contrasts with the
STAE query-oracle reference crossing without identifying its upstream cause.

The original OfficeHome fitted scale was bounded to $[.5,2]$; the full positive
envelope is a prospectively declared diagnostic extension, not an original
deployment search. Within $[.5,2]$, target common/query bounds are 63.170/65.201\%,
and the sharing gap is 2.031 points, exceeding 2 points in only 2/4 routes.
The larger 10.050-point gap therefore belongs specifically to the full positive
envelope. All 480 original class/action top-1 summaries match within $1.12\times10^{-16}$;
weighted witnesses and error identities agree exactly. No per-image outcomes
are exported. The four overlapping routes are descriptive cross-application
evidence, not independent populations. Labels inform bounds only; no deployable
query selector, new alignment operator or positive UoB component transfer follows.

\subsection{What the capacity comparison identifies}
\label{app:capacity-inference}

This subsection states elementary implications used to interpret the empirical
capacity results. It supplies no new oracle or general decision theorem.
Fix an evaluated panel $D=\{(x_i,c_i,w_i)\}_{i=1}^n$, with nonnegative
weights summing to one, query inputs $x_i$, correct indices $c_i$,
a gallery, a tie rule, and a nonempty correction
family $\mathcal F_0$ whose shared actions are defined on every query. Let $s_i(a)\in\{0,1\}$ denote correctness of action $a$,
$A_D(a)=\sum_iw_i s_i(a)$, and $A_{\rm ref}=A_D(r)$ for reference $r$.
Define shared-action capacity and its querywise relaxation by
\[
 C_D(\mathcal F_0)=\sup_{a\in\mathcal F_0}A_D(a),\qquad
 U_{q,D}(\mathcal F_0)=\sum_iw_i\sup_{a\in\mathcal F_0}s_i(a).
\]
Every $a\in\mathcal F_0$ satisfies
\begin{equation}
 A_D(a)\leq C_D(\mathcal F_0)\leq U_{q,D}(\mathcal F_0).
 \label{eq:capacity-inference}
\end{equation}
For the positive-scale family, shared actions use $\mathcal A$, giving
$C_D(\mathcal F_0)=U_c$. Section~\ref{sec:capacity} allows each query's scale
to lie in its own domain $\mathcal A_i$. This can further relax legality,
so $U_{q,D}(\mathcal F_0)\le U_q$. A deficit in either querywise bound
therefore excludes shared recovery. The main text's positive $U_q$ result
licenses query-specific legal choices; it need not give choices valid for
all other queries. In the reported STAE and OfficeHome panels, both domain
conventions give the same querywise capacity
(Appendix~\ref{app:exact-capacity}). Fixed nonnegative averaging weights
preserve these bounds.

\paragraph{Fitted failure versus family exclusion.}
For a fitted action $a_f\in\mathcal F_0$, an observed $A_D(a_f)<A_{\rm ref}$ rejects recovery by $a_f$. A finite nonempty
evaluated subset $S_0\subset\mathcal F_0$ provides only a lower bound
$\max_{a\in S_0}A_D(a)\leq C_D(\mathcal F_0)$; without additional structure,
its failure does not exclude untested members. In contrast,
$U_{q,D}(\mathcal F_0)<A_{\rm ref}$ excludes reference recovery by every
shared action and even by a separate choice for every query. The comparison
concerns this panel and family; it says nothing about a different map,
representation or population. Verification of a complete reachable set,
rather than failure to find one action, has established precedents in
recourse \citep{kothari2024recourse}.

\paragraph{Positive capacity and the quantifier boundary.}
If $U_{q,D}\geq A_{\rm ref}$, querywise recovery is not excluded. Because
the panel is finite and success is binary, label-informed per-query choices
can attain $U_{q,D}$. This does \emph{not} imply
$C_D\geq A_{\rm ref}$: exchanging a shared supremum for a sum of per-query
suprema relaxes the requirement of one common action. Nor does it supply a
selector learnable from legal source information or guaranteed to transfer
to new queries. This is the familiar distinction between a per-instance
oracle and a learned selector \citep{lindauer2019competitions}. Here,
``retained capacity'' means retained querywise possibility, not demonstrated
shared-action sufficiency or a recommendation to continue searching.

\paragraph{What exclusion adds to fitted-action validation.}
If the reference already outperforms every evaluated family member,
removing those members leaves the selected action unchanged under the same
scoring and tie rules. When $U_q<A_{\rm ref}$, complete capacity additionally
excludes recovery by untested family members. When calculated
from the same scores and labels, this is an additional conclusion from
those data, not an independent observation or a demonstrated search benefit.

\paragraph{Exclusion does not prescribe replacement.}
No inequality above orders an action in a different family $\mathcal F_1$
against $r$ or against the best legal $\mathcal F_0$ action. Changing the
family may be necessary for reference recovery yet still fail to achieve it.
The capacity deficit therefore supplies neither an $\mathcal F_1$-success
theorem, a search-cost guarantee, a source-to-target transport guarantee,
nor a deployable repair policy. The empirical contribution in the main text
is the reference-crossing contrast on the specified alignment paths.

\section{Supporting capacity forecasts and interim recurrence}
\label{app:forecasts}

\subsection{Source-informed capacity-retention prediction}
\label{app:capacity-retention}

This test retains the 46 matched UoB routes described above, including the
original encoders, source-selected regularization, ridge-map factors, DCR
centering, observed-identity masks, two identity-disjoint halves and ten-way
galleries. For each outer person, the cyclic encoder-included source validator
and encoder-excluded target are both excluded from the 44-person map fit.
The validator is not excluded from encoder training. Evaluator DCR calibration
uses fitting identities only. The positive-scale family and first-index tie
convention are identical on source and target. All common bounds optimize one
scale per fixed map/panel; counts are pooled across the two folds within a
route, then routes are averaged equally.

\paragraph{Forecast, amendment and outcome timing.}
Superscript $s$ denotes source evaluation. Source surplus $V^s=U_q^s-A_{\rm ref}^s$ is compared with
$B_c^s=U_c^s-A_{\rm ref}^s$ and fitted-action
$B_f^s=A_f^s-A_{\rm ref}^s$. For each quantity, a value at least $+.02$
predicts retention, at most $-.02$ predicts insufficiency, and the remainder
abstains. The source rule predicted retention everywhere, failing an initial
qualification requiring nonconstant within-cohort predictions. That result
was preserved. A subsequent source-informed amendment specified the one-sided
target-capacity consequence before calculating that endpoint. It retained
all source predictions, the 2-point margin, all 46 routes and all 92 maps;
no source map was refitted or target-driven rule selected.

The predeclared primary was the equal-route mean target surplus. The 39
route disagreements and 75 map disagreements with common-scale forecasts
were also declared before target capacity and are reported in full, alongside
the remaining units. The disagreement count is not a retrospectively
substituted primary endpoint. Source predictions and this analysis plan were
recorded before the new capacity calculation, but the cohort, representations
and old action outcomes had been analyzed previously. The test has prospective
ordering relative to this endpoint; it is not a sealed-cohort confirmation
or evidence that prior related outcomes could not influence its design.

\begin{center}
\small
\begin{tabular}{lrr}
\toprule
Fixed-path measurement & Source (\%) & Target (\%)\\
\midrule
DCR reference &24.094&16.478\\
Fitted ridge &17.467&13.864\\
Common-scale capacity $U_c$ &22.208&17.602\\
Querywise capacity $U_q$ &39.261&32.840\\
\bottomrule
\end{tabular}
\end{center}

\paragraph{Prediction consequences and constant control.}
The source common mean is 1.886 points below DCR, inside the abstention band;
source query surplus is 15.167 points. Target query surplus is 16.362 points
(range 9.205--22.917 across routes), exceeding the margin in all 46 routes.
Target common surplus is only 1.124 points; it is a different endpoint.

\begin{center}
\small
\begin{tabular}{lrrrr}
\toprule
Source forecast & Retain & Insufficient & Abstain & Matched target state\\
\midrule
Fitted-action surplus &0&43&3&0/46\\
Common-scale surplus &7&24&15&7/46\\
Query-capacity surplus &46&0&0&46/46\\
Constant retention &46&0&0&46/46\\
\bottomrule
\end{tabular}
\end{center}

All 24 negative-common and all 15 abstaining-common routes instead have
materially retained target query capacity: 39/39 source-defined disagreements
support the capacity forecast. Abstention is unresolved evidence, not an
incorrect negative prediction. At map level, query forecasts match 92/92
target states, common forecasts 17/92 and fitted forecasts 1/92; all 75
disagreements support retention. Target map surpluses range 5.042--27.119
points. The maps share people and fitting data; even the LOSO routes overlap
in training. These counts describe recurrence, not independent Bernoulli
trials. Original DCR and ridge ranks match exactly in 21,930 source and 21,930
target comparisons; the original failed component prediction is unchanged.

The querywise forecast correctly anticipates the target capacity state
where the common-scale forecast is negative or abstains. Constant retention ties, so neither
within-cohort two-sided discrimination nor superiority to application-identity
predictions is established. The ordinary surplus labels here are explicit
capacity-forecast heuristics, not logically valid whole-family exclusion
certificates or a demonstrated failure of deployment model selection. No
learnable selector or guarantee that further search pays off follows.

\subsection{PKU interim capacity evaluation}
\label{app:pku-interim}

We evaluated the first 15 completed PKU participants using the same 46 UoB
encoders and 92 cached maps per participant. Source capacity forecasts were
fixed before any PKU samples or task outcomes were accessed; the authors
report no prior PKU model training or selection. The original target plan specified 47 participants from the official EEG
inclusion lists and their equal-participant mean capacity surplus. Two
roster entries were ineligible before outcomes: CB036 has no EEG and
CB082 is absent from the official inclusion list.

\paragraph{Two interim looks and sample inclusion.}
The time required for CPU preprocessing prompted an initial pause and a
three-person analysis
specified before opening those participants' retrieval or capacity outcomes.
Four participants had completed preprocessing then; only the first three,
CB001--CB003, were evaluated. After observing their results, we resumed
preprocessing. CPU preprocessing cost and an interruption limited the second analysis
to 15 completed participants. We included that entire
completed prefix, fixing its membership before computing the additional
12 participants' outcomes. The earlier three results were reused unchanged;
no participant was excluded on the basis of a capacity outcome. This is an
interim, availability-limited sample of the original roster, not a new
47-person confirmatory plan or a randomly selected 15-person cohort.

Every participant uses all 46 models, the original two identity-disjoint
fitting/evaluation halves, ten-way galleries, positive-scale paths and
2-point state margin. DCR calibration uses the participant's fitting
identities; there is no PKU encoder training, source-map refitting or
target-based model selection. We pool observed evaluation-query counts
across the two folds within each route, average routes within a participant,
then average participants equally. The same rule separately summarizes the
initial three and the newly evaluated twelve; the latter is a descriptive
extension check, not a replacement primary endpoint.

\begin{center}
\small
\begin{tabular}{lrrrr}
\toprule
PKU participant & DCR (\%) & $U_c$ (\%) & $U_q$ (\%) & $U_q-\mathrm{DCR}$ (pp)\\
\midrule
CB001 &17.237&16.336&30.535&+13.298\\
CB002 &16.585&15.716&33.822&+17.237\\
CB003 &16.205&17.364&33.967&+17.763\\
\midrule
CB006 &12.970&17.832&33.168&+20.198\\
CB008 &15.336&18.092&34.091&+18.756\\
CB009 &18.375&17.618&31.979&+13.604\\
CB011 &10.981&14.588&29.408&+18.427\\
CB012 &10.943&16.131&29.585&+18.643\\
CB013 &18.379&18.678&34.040&+15.661\\
CB015 &20.899&19.583&35.047&+14.149\\
CB016 &14.408&17.755&35.137&+20.729\\
CB019 &16.182&17.500&33.400&+17.218\\
CB020 &15.372&15.681&30.453&+15.081\\
CB022 &10.615&14.262&30.098&+19.483\\
CB023 &16.676&18.859&33.804&+17.129\\
\midrule
Initial 3 mean &16.676&16.472&32.775&+16.099\\
New 12 mean &15.094&17.215&32.518&+17.423\\
All 15 mean &15.411&17.066&32.569&+17.158\\
\bottomrule
\end{tabular}
\end{center}

\paragraph{Capacity and reference consequences.}
All 15 participants exceed the 2-point query-capacity margin, with mean
surpluses ranging from 13.298 to 20.729 points. All 690 routes retain capacity;
the smallest route surplus is 8.597 points. In each participant, all 39
source-defined query/common disagreements support retention: 24 routes had
source-common insufficiency and 15 had abstention. Abstention is not an
incorrect negative prediction. Constant retention ties on every route.
These are 15 target participants conditional on a shared source model bank,
not 690 independent route replications or 585 independent disagreement tests.

The fixed ridge action averages 13.803\%, below DCR's 15.411\%, whereas
$U_c$ averages 17.066\%. Common capacity exceeds DCR by 1.656 points overall
(11 participants positive, four negative); the new twelve's mean surplus
is 2.120 points. Thus PKU does not establish common-scale incapacity or a
need for query adaptation. The new twelve's $U_q$ is similar to the initial
three's (32.518 versus 32.775\%); their larger query surplus accompanies a
lower DCR reference, not improved model performance. Every participant's
route-mean DCR exceeds the nominal 10\% chance level, but three are only
10.615--10.981\%. At route level, 23/690 DCR accuracies are at or below
10\% (minimum 7.950\%). These are descriptive competence checks, not a
claim that every route is significantly above chance; all routes are retained.

This interim check found only positive cases, including the twelve newly
evaluated participants. Forecasts preceded data access, but continuation
followed the first interim result and the second sample size reflects
preprocessing availability and cost. The interim analysis covered 15 of
the planned 47 participants. We make no sequentially calibrated
significance claim from these interim looks. Neither superiority to constant
retention, a two-sided predictive rule, a deployable query selector, nor
extension of the component-ordering claim follows.

\section{Supporting score-to-order tests}
\label{app:score-full}

\subsection{Score-to-order diagnosis and prediction tests}
\label{app:score-to-order}

Sections~\ref{sec:repair-transfer} and~\ref{sec:capacity} evaluate repair with
top-1 accuracy. A separate THINGS source study explains why changes in
similarity scores must also be checked against candidate order. On fixed
200-way retrieval panels, it compares Procrustes $T_1$ with $T_2$, which
uses the same map and centering means but adds a positive scale fitted to
reduce squared distances between paired source representations. The scale
multiplies the centered output before the mean is added back; $T_1$ uses
scale one. Each metric selects the correction with its best observed value;
only exact ties favor the simpler correction. Angular scoring averages
cosine similarity to the correct candidate and favors $T_2$. Normalized
rank utility rescales the correct candidate's rank to $[0,1]$, with higher
values better; it favors $T_1$. Both preferences hold in all ten people.

To separate score changes from order changes, let $s_{ij}$ be the cosine
score of query $i$ against candidate $j$ in a gallery of $K>1$ candidates,
and let $c_i$ index its correct candidate, whose score is $s_{i c_i}$.
Its mean competitor score is
$\bar s_{i,\rm comp}=(K-1)^{-1}\sum_{j\ne c_i}s_{ij}$, and its mean
correct-minus-competitor margin is $M_i=s_{i c_i}-\bar s_{i,\rm comp}$.
For this $T_1$--$T_2$ comparison, $\Delta$ denotes $T_2$ minus $T_1$.
A larger correct score need not increase $M_i$: the competitor scores can
rise by more.

Order depends on which competitors outrank the answer. A violation means
that a competitor scores higher, or ties and precedes the answer in the
fixed candidate order. Let $R_i$ be one plus the number of such violations,
so rank one is best. Define normalized rank utility
$U_i=1-(R_i-1)/(K-1)$, which ranges from zero to one and increases as rank
improves. For $T_1\to T_2$, let $C_i^+$ count violations removed and $C_i^-$
count violations introduced. These superscripts label favorable and adverse
crossings. The denominator $K-1$ is the number of incorrect candidates.
Using the same gallery and tie rule at both
endpoints gives
\begin{equation}
 \Delta M_i=\Delta s_{i c_i}-\Delta\bar s_{i,\rm comp},
 \qquad \Delta U_i=\frac{C_i^+-C_i^-}{K-1}.
 \label{eq:crossings}
\end{equation}
These standard identities distinguish the average score margin from the
net change in candidate order. $U_i$ measures rank utility, not top-1
accuracy or the scale-family capacities $U_c,U_q$ of Section~\ref{sec:capacity}.

Decomposing the already observed $T_1$--$T_2$ difference makes this
distinction measurable.
Correct scores rise by $0.08325$, but mean competitor scores rise by
$0.17784$, giving a mean-margin change of $-0.09459$. Favorable and adverse
crossing rates are $0.005026$ and $0.007352$ per incorrect candidate pair;
their difference recovers the $-0.002326$ change in normalized rank utility.
For 200 candidates, this corresponds to a mean worsening of about
$0.463$ rank positions. The
summaries average queries within each context, then contexts within each
person and people equally. All ten people exhibit the correct-score rise,
larger competitor rise, margin decline and net adverse order. The rates
account for the observed rank change; mean-margin erosion alone does not
imply it.

A prespecified test examines intermediate scales between $T_1$ and $T_2$.
Let $\hat\alpha>0$ be the
source-fitted scale of $T_2$, and define
$\alpha(\lambda)=1+\lambda(\hat\alpha-1)$, where $\lambda\in[0,1]$ moves
from $T_1$ at zero to $T_2$ at one. At the three prespecified interior
points $\lambda\in\{0.25,0.5,0.75\}$, mean margin deteriorates, yet normalized
rank utility averaged over those points improves slightly in all ten
people. The frozen prediction that this score pattern would accompany net rank
harm on average over the interior therefore fails. The adverse cohort-mean rank response occurs at the fitted
endpoint on this grid; individual adverse crossings can occur earlier.

The next test asks where adverse crossings accumulate. It uses the remaining
654 concepts outside the earlier task panels. Their representation
agreement had already been examined, but their retrieval outcomes were
withheld when the prediction was fixed. Baseline margin reserve is the
correct-minus-competitor score difference for one query--competitor pair
at $T_1$. Within each context, pairs with
strictly positive reserve are sorted into three groups of approximately
equal size: low, middle and high reserve. Ties and already violating pairs
are excluded from the groups, and group membership is fixed before
later path scores are evaluated. Crossing burden is the fraction of each
group that becomes a violation, averaged over the same three interior
points. It is a sampled mean rate, not a continuous area under a curve.

All ten people have greater crossing burden in the low-reserve than the
high-reserve group. The middle and high groups both have zero observed
burden, so the result does not support a strict three-group ordering.
This comparison is empirical: baseline reserve alone does not fix the size
of each pair's subsequent margin change. It supports a prediction on a
withheld task panel within the same source population. Together, these
studies support checking actual candidate order when interpreting score
improvement; they do not establish a common mechanism for the two repair
headlines. The following subsections report the full path outcomes and the
reserve prediction, including the failed stronger predictions.

\subsection{Representation recurrence and the failed interior prediction}
\label{app:a11a12}

The representation prediction and scale path were frozen before their outcomes. Both preselected representations satisfy the full four-direction conjunction in every physical
subject. The scale-path test instead fails its mean-interior conjunction in every
subject: continuous score and mean-margin directions persist, but the net
rank direction is favorable on average over the interior. Adverse crossings
need not be absent when net rank improves. In Table~\ref{tab:a11a12}, $s^+$ and $s^-$ abbreviate the panel-mean
correct and competitor scores. Their differences use the same averaging;
$\Delta M$ and $\Delta U$ follow Equation~\eqref{eq:crossings}. The table reports person-level aggregates; contexts and
representations are not treated as population replicates.

\begin{table}[h]
\caption{Prespecified representation recurrence and controlled-path boundary.
All changes are from the scale-one baseline.}
\label{tab:a11a12}
\centering
\scriptsize
\setlength{\tabcolsep}{3.5pt}
\begin{tabular}{@{}lrrrrr@{}}
\toprule
Condition & $\Delta s^+$ & $\Delta(s^-\!-s^+)$ & $\Delta M$ & $\Delta U$ & Directional subjects \\
\midrule
STAE & .083775 & .082578 & -.082578 & -.010095 & 10/10 \\
TSconv & .076767 & .090840 & -.090840 & -.002958 & 10/10 \\
\midrule
Path $\lambda=.25$ & .023492 & .015794 & -.015794 & .000461 & 0/10 adverse rank \\
Path $\lambda=.50$ & .046643 & .035990 & -.035990 & .000684 & 0/10 adverse rank \\
Path $\lambda=.75$ & .067564 & .061819 & -.061819 & .000210 & 4/10 adverse rank \\
Path $\lambda=1$ & .083246 & .094594 & -.094594 & -.002326 & 10/10 adverse rank \\
\bottomrule
\end{tabular}
\end{table}

\subsection{Reserve prediction on withheld task outcomes}
\label{app:a13}

NEAR, MID and FAR denote the low-, middle- and high-reserve groups,
respectively. The reserve study uses the deterministic complement of the source-task panels, containing
$131/131/131/131/130$ concepts across the five folds. Candidate-relative task
outcomes for this complement were withheld before the prediction was frozen.
All 450 contexts are competent, and inference remains at the ten physical
subjects. Table~\ref{tab:a13} reports the prespecified reserve contrast and its
descriptive controls.

The risk set includes only strictly positive baseline margins; ties and
already violating pairs are excluded. Within each context, pairs are ordered
by (margin, query index, candidate index), then split into three balanced
groups. A competent context requires at least 300 risk pairs; a competent
subject requires at least 40 of 45 contexts. Contexts receive equal weight,
not weight proportional to their pair count. The primary branch requires all
subjects competent, at least nine with erosion in every band, at least nine
with positive NEAR-minus-FAR contrast, and a positive lower endpoint of the
10,000-draw subject bootstrap interval. A fixed hash of pair indices supplies a control partition of matched sizes
without using margins. This partition, the MID band and
endpoint are descriptive and cannot rescue the primary prediction. Each
path-point crossing rate records violations at that point relative to the
baseline; it does not count an unobserved crossing and return between sampled
points. This support rule tests the availability of pairs, not above-chance retrieval.
No practical-action margin is imposed on the crossing contrast.

\begin{table}[h]
\caption{Prospective margin-reserve prediction. Sampled mean crossing rates and margin
changes are first aggregated within context and then within physical subject.}
\label{tab:a13}
\centering
\small
\begin{tabular}{@{}lrrr@{}}
\toprule
Quantity & NEAR & MID & FAR \\
\midrule
Interior crossing rate & .005102 & 0 & 0 \\
Interior mean margin change & -.017158 & -.038019 & -.061720 \\
Endpoint crossing rate & .019587 & 0 & 0 \\
\bottomrule
\end{tabular}
\end{table}

The primary NEAR-minus-FAR contrast is positive in $10/10$ subjects, with
mean $.005102$, 95\% bootstrap interval $[.004195,.005848]$, and nominal one-sided sign
$p=.0009766$ conditional on independent null signs. Shared fitting prevents
treating this as calibrated population significance. The fixed size-matched hash contrast has mean $-.0000213$, bootstrap interval
$[-.0000715,.0000261]$, with five positive and five negative person contrasts. The descriptive strict three-band
order is not supported ($0/10$), because MID and FAR are tied at zero. This
distinction is important: the reserve test supports low-reserve localization, not a smooth
monotone tertile law.

\section{Retrieval boundaries under different information conditions}
\label{app:joint-transfer}

\paragraph{Joint person and concept holdout in THINGS.}
The separate terminal THINGS test excludes both the target person and
200 target concepts from encoder training and selection. It reuses the
source-only TSconv training recipe in Appendix~\ref{app:protocol} and fixes
the map and scale before target retrieval outcomes. Its one unlabeled
centroid uses the full target query panel, so the evaluation is transductive.
It does not establish streaming adaptation without that panel.

The geometry-selected correction $T_2$ worsens mean rank relative to DCR
by 1.2190 positions, with improvement in only one of ten people. Source
rank validation had selected $T_1$ over $T_2$. This result therefore tests
the geometry-selected action; it does not identify a failure to transfer
an action chosen by source-task validation. Nor does it extend the matched
radius gains to concepts unseen by the encoder.

\paragraph{Original UoB retrieval favors centering.}
A separate 46-person LOSO study uses four category-specific 20-way identity
galleries and two states: task-irrelevant trials and task-relevant non-target
trials. All six action/state combinations exceed chance in normalized rank
utility: $U_i=1-(R_i-1)/(K-1)$ for answer rank $R_i$ and $K=20$
candidates, with $U$ its panel mean. Their mean excess over chance ($U-.5$) ranges from .048820 to .059930.
Nevertheless, both corrections underperform DCR in each state:
\begin{center}
\small
\begin{tabular}{@{}lrr@{}}
\toprule
Utility difference & Task irrelevant & Task relevant, non-target \\
\midrule
$T_1-\mathrm{DCR}$ & $-.008111$ & $-.005206$ \\
$T_2-\mathrm{DCR}$ & $-.004063$ & $-.002167$ \\
$T_2-T_1$ & $+.004048$ & $+.003039$ \\
\bottomrule
\end{tabular}
\end{center}
The last row shows that the source-fitted scale improves on Procrustes
without restoring the centering reference. Its gains remain below the
prespecified normalized-utility margin $2/199$. This numerical margin was
inherited from the original THINGS screen; it is not two rank positions
in the 20-way UoB galleries. All UoB scales reach the fitted upper bound 2,
whereas the THINGS source scales lie in $[.5,.512398]$. These are different
representations, galleries and information conditions, so the comparison
identifies neither a causal scale-direction effect nor a population cause.
The matched 10-way UoB component and capacity studies retain their separate
protocols (Appendices~\ref{app:matched-membership} and~\ref{app:forecasts}).

\end{document}